%% file: main.tex
\documentclass[11pt]{article}

\usepackage[preprint]{acl}

\usepackage{times}
\usepackage{latexsym}
\usepackage{amssymb}

\usepackage[T1]{fontenc}

\usepackage[utf8]{inputenc}

\usepackage{microtype}

\usepackage{inconsolata}

\usepackage{graphicx}
\usepackage{rotating}
\usepackage{placeins}
\usepackage{listings}
\usepackage{colortbl}
\usepackage{tcolorbox}

\usepackage{multirow}

\usepackage{booktabs}

\usepackage{float}
\newfloat{code}{htbp}{lop}
\floatname{code}{Listing}

\newcommand{\AMIAD}[0]{\textsc{AMIAD}}
\newcommand{\cpt}[0]{\textsc{CPT}}
\newcommand{\ift}[0]{\textsc{IFT}}

\newcommand{\mistralsept}[0]{\texttt{\small{Mistral-7B-Instruct-v0.3}}}
\newcommand{\qwensept}[0]{\texttt{\small{Qwen2.5-7B-Instruct}}}
\newcommand{\closed}[0]{\texttt{Control}}
\newcommand{\open}[0]{\texttt{Extend}}
\newcommand{\closedruna}[0]{\texttt{Ctrl-1}}
\newcommand{\closedrunb}[0]{\texttt{Ctrl-2}}
\newcommand{\closedrunc}[0]{\texttt{Ctrl-3}}
\newcommand{\openruna}[0]{\texttt{Ext-1}}
\newcommand{\openrunb}[0]{\texttt{Ext-2}}
\newcommand{\openrunc}[0]{\texttt{Ext-3}}
\newcommand{\doc}[1]{\texttt{\small #1}}

\newcommand{\rang}[1]{$_{ (#1)}$}

\newtcolorbox{promptbox}[2][]{%
  colback      = green!5!white,
  colframe     = green!75!black,
  fonttitle    = \bfseries,
  colbacktitle = green!85!black,
  title        = {\small #2},#1,
  fontupper    =\ttfamily\fontsize{8pt}{8pt}\selectfont,
  boxrule      = 0.5mm, 
  left=2mm, 
  right=2mm, 
  top=2mm, 
  bottom=2mm, 
}

\newtcolorbox{promptwheelbox}[2][]{%
  colback      = yellow!5!white,
  colframe     = yellow!75!black,
  fonttitle    = \bfseries,
  colbacktitle = yellow!85!black,
  title        = {\small #2},#1,
  fontupper    =\ttfamily\fontsize{8pt}{8pt}\selectfont,
  boxrule      = 0.5mm, 
  left=2mm, 
  right=2mm, 
  top=2mm, 
  bottom=2mm, 
}

\newtcolorbox{pydanticbox}[2][]{%
  colback      = blue!5!white,
  colframe     = blue!75!black,
  fonttitle    = \bfseries,
  colbacktitle = blue!85!black,
  title        = {\small #2},#1,
  fontupper    =\ttfamily\fontsize{8pt}{8pt}\selectfont,
  boxrule      = 0.5mm, 
  left=1.5mm, 
  right=1.5mm, 
  top=1.5mm, 
  bottom=1.5mm, 
}
\title{Language Model Adaptation for the French Defense Domain}
\author{
  {\bfseries Ismaël Rousseau$^{1}$, Claire Perroux$^{1}$, Pierre Adam$^{1}$} \\
  {\bfseries Thomas Girault$^{2}$, Lionel Delphin-Poulat$^{1}$, Morgan Veyret$^{1}$} \\
  {\bfseries Gwénolé Lecorvé$^{1}$, Géraldine Damnati$^{1}$} \\
  $^{1}$Orange Research, France \\
  $^{2}$Ouest-France, France \\
  \texttt{first.last@orange.com}, \texttt{first.last@ouest-france.fr}
}

\begin{document}

\maketitle

\begin{abstract}
Adapting language models to domains is essential for real-world applications while preserving general language capabilities. In this work, initiated in the context of the EvalLLM2025 challenge organized by \AMIAD, we address the double challenge of domain and language adaptation by adapting large language models for the French defense sector. We frame this setting as a practical trade-off between domain knowledge acquisition, preservation of instruction-following abilities, and adaptation cost. Our approach combines high-quality adaptation data, a multi-faceted evaluation protocol, and a straightforward pipeline mixing continued pre-training with instruction fine-tuning. Experiments show that instruction fine-tuning alone is a strong baseline, while continued pre-training can improve factual domain knowledge but may degrade generation quality and instruction following unless followed by sufficiently diverse instruction tuning. Contrastive experiments further suggest that stronger general-purpose base models are not necessarily easier to adapt. The models and releasable controlled datasets are available at \url{https://huggingface.co/collections/Orange/french-defense-lms}.
\end{abstract}

\section{Introduction}

Language Model (LM) domain adaptation aims to improve performance on specialized tasks while preserving general capabilities, including instruction following. This is especially important for small LMs deployed by organizations that require data control for sovereignty and efficiency. Although it has long been studied in language modeling~\cite{della1992adaptive,seymore1997using,bellegarda2004statistical,lecorve2008unsupervised,axelrod2011domain}, domain adaptation remains essential for transformer-based LMs in real-world applications.

This paper studies both domain and language adaptation for French defense-administration use cases, where technical, historical, geographical, organizational, and procedural knowledge is required. The target is to ease administrative/documentary work, not operational military decision-making.
We examine a simple two-stage pipeline combining Continued Pre-Training (\cpt) and Instruction Fine-Tuning (\ift) on domain-specific data. Rather than seeking a single best model, we characterize trade-offs among targeted knowledge, preservation of general abilities, and adaptation cost. This work was initiated based on the EvalLLM2025 challenge, organized by the \textit{Agence ministérielle sur l'intelligence artificielle de défense} (\AMIAD) within the French Ministry of the Armed Forces, seeking models with a good compromise between defense-domain performance, general-domain non-regression, and carbon footprint.

Our contributions are threefold: (i) we curate domain-specific texts and instructions from controlled and additional sources; (ii) we develop a multi-axis evaluation protocol for domain performance, general-task non-regression, and environmental cost; and (iii) we compare \cpt{} and \ift{} configurations, including contrastive experiments with two base LMs, to assess how data preparation affects targeted skills. \cpt{} and \ift{} datasets and models are publicly available.\footnote{\url{https://huggingface.co/collections/Orange/french-defense-lms}}

The remainder of this paper is organized as follows. Section~\ref{sec:relatedwork} reviews related work on domain adaptation, defense-oriented resources, and instruction data preparation. Section~\ref{sec:data} describes the adaptation data, and Section~\ref{sec:evaluation} presents the evaluation tasks. Section~\ref{sec:adapt} describes the adaptation setup, while Section~\ref{sec:experimental_results} reports the experimental results and carbon footprint analysis.

\section{Related Work}
\label{sec:relatedwork}

Many works have recently been published on domain adaptation for LMs, with application domains such as medicine~\cite{han2023medalpaca,labrak2024biomistral,wu2024pmc}, finance~\cite{wu2023bloomberggpt,lee2025large,liu2025fin} or telecommunications~\cite{barboule2024telcolm,maatouk2024tele,11097898}. These studies show that domain specialization usually requires both domain-specific corpora and adapted evaluation protocols. In contrast, our target setting combines two less documented constraints: the defense domain and the French language.

Few related resources are available for military and defense-oriented language technologies. The MilGLUE benchmark in English was introduced by \citet{hallapy2023milglue} but the dataset needs further curation. \cite{ruiz2024fine} proposed a fine-tuning experiment and introduced the MilBench evaluation dataset, a benchmark of 4 tasks inspired by MilGlue, which has not been publicly released. For French, \cite{giordano:hal-04708175} introduce the POPCORN dataset in the military domain, focused on Named Entity Recognition and Relation Extraction. These resources are important precedents, but they do not cover the full adaptation of instruction-tuned LMs for French defense-domain use cases with a joint evaluation of domain capabilities, general tasks and adaptation cost.

Regarding the issue of data collection and preparation for domain adaptation, several approaches have been proposed to retrieve documents~\cite{hashemi2023dense,ji-etal-2024-robust}, clean texts~\cite{penedo2023refinedweb,xu2024cleaner}, and generate instructions~\cite{gandhi2024better,long2024llms}. Our work follows this line, with a focus on auditable domain sources, structured generation of instruction data, and the explicit separation between controlled and additional corpora.
Several fine-tuning approaches have also been studied to adapt LMs. While full fine-tuning (FFT) is the default one, several works also rely on parameter-efficient training approaches to reduce computational costs and memory requirements~\cite{hu2022lora,dettmers2023qlora}. However, recent work has shown that these approaches can exhibit different training dynamics and performance characteristics compared to FFT, with LoRA potentially underperforming in domain-specific tasks while better preserving general capabilities ~\cite{biderman2024lora}. In addition, reinforcement learning can address overfitting issues at the token level in traditional supervised learning~\cite{shao2024deepseekmath}, especially for tasks where the correct answer can be expressed in several different ways but we have not explored these approaches in the current study.

\section{Domain-Specific Adaptation Data}
\label{sec:data}

To adapt the baseline LM, we curated specialized datasets for both Continued Pre-training (\cpt{}) and Instruction Fine-Tuning (\ift{}). This section details data sources, the key steps to prepare domain-specific texts, and how instructions were derived.

\subsection{Domain-Specific Texts}

\paragraph{Sources.}

Our adaptation corpus was compiled from four distinct data source types covering the defense domain, namely internal ministerial documents, institutional websites, Wikipedia and news articles.
The first three source types were provided by the EvalLLM2025 organizers. The 2,864 internal documents of the French Ministry of the Armed Forces mainly correspond to the Army official bulletin (\textit{Bulletin officiel des armées}) and, in a smaller proportion, to documents on military doctrines, training and regulation.
3,257 web pages were extracted from institutional defense websites (\texttt{Web}) such as the Army General Staff activities and websites from the Ministry of the Armed Forces. 
Additionally, 2,847 pages were extracted from the "Army" portal on Wikipedia. 

These sources were manually vetted for their relevance and reliability.
The nature and content of the documents are quite varied: reports about organizational questions, programs, operational actions, description of military material, legal/regulatory texts, geopolitical analyses, etc.
To augment our data, we added 10,910 news, magazine and blog articles (\texttt{News}) specialized on defense and military questions from the SIPA-Ouest-France archives. This additional corpus contains 7,800 articles from \textit{Ouest-France}, 755 articles from the \textit{Lignes de défense} blog, and 2,355 articles from \textit{Le Marin}. Articles were restricted to the period between January 1, 2022 and May 16, 2025 to minimize data overlap with the training set of the baseline model. The \textit{Ouest-France} subset was selected using a CamemBERT-based classifier~\cite{Martin_2020} trained to identify articles associated with the following IPTC categories~\cite{iptc2020newscodes}: war and conflict/weaponry, politics/defense, and economy/defense industry. A final length filter retained articles between 200 and 3,000 words. The impact of this additional data is analyzed in Sec.~\ref{sec:evaluation}.

We have chosen to group the first three source types under the denomination "\texttt{Controlled}" while journalistic data are considered as "\texttt{Additional}" data. The motivation is that, for many domain-specific adaptation scenarios in a company or an institution, documents, institutional web pages and Wikipedia can be treated as controlled or directly auditable sources, provided that access rights and copyright constraints are respected. Journalistic data are therefore considered separately as an additional source.

\begin{table}[t!]
    \scriptsize
    \centering
    \begin{tabular}{lrlp{3.2cm}}
         \toprule
         \textbf{Source} & \textbf{\# docs} & \textbf{Group} & \textbf{Main content} \\
         \midrule
         \texttt{Documents} & 2,864 & Controlled & Internal documents from the French Ministry of the Armed Forces, including the \textit{Bulletin officiel des armées}, military doctrines, training documents, regulations, reports and magazines. \\
         \midrule
         \texttt{Web} & 3,257 & Controlled & Institutional web pages from the Ministry of the Armed Forces, including pages on the Army, Air and Space Force, Navy, DGA, EMA, SGA and other ministry entities. \\
         \midrule
         \texttt{Wikipedia} & 2,847 & Controlled & French Wikipedia pages from the "Army" portal. \\
         \midrule
         \texttt{News} & 10,910 & Additional & Defense-related journalistic articles from SIPA-Ouest-France archives: \textit{Ouest-France}, \textit{Lignes de défense} and \textit{Le Marin}. \\
         \bottomrule
    \end{tabular}
    \caption{Overview of the document sources used for adaptation. Controlled sources were provided by the EvalLLM2025 organizers; additional journalistic sources were provided through the Orange/Ouest-France collaboration.}
    \label{tab:source-overview}
\end{table}

\paragraph{Preprocessing.}
The dataset comprised documents in various formats: HTML (10,910), Markdown (3,235), plain text (2,843), PDF (2,789), Word (31), and PowerPoint (2).
Text extraction, primarily using off-the-shelf tools, involved segmenting documents to fit the target model's 8K token context window. Specifically, PDF and Word documents were segmented by newlines\footnote{This may not be optimal but a reasonable choice due to headers and footer remaining after text scrapping.}, Markdown by section breaks, and raw text by newlines to preserve paragraphs. HTML pages inherently fit the 8K limit. Segments under 350 tokens were discarded.
Notably, documents containing dense terminological information, such as glossaries, acronym lists or translated technical terms were specifically parsed and converted into structured tabular data to provide a concentrated learning signal.

\paragraph{Statistics.}
Table~\ref{tab:text-stats} presents the final statistics of our adaptation corpus. While its overall size is modest compared to the billion-token datasets often cited in the literature, it is dense with in-domain information, making it highly suitable for targeted model adaptation. For each source type, the segments are divided into a training partition (80\%), validation (10\%), and test (10\%). The split is performed at the segment level rather than at the original document level. This pragmatic choice should be kept in mind when interpreting results on synthetic test sets derived from the same source.

\begin{table}[t!]
    \scriptsize
    \centering
    \begin{tabular}{@{}lcccc@{}}
         \toprule
          & \textbf{Documents} & \textbf{Web} & \textbf{Wikipedia} & \textbf{News} \\
         \midrule
         Nb sources & 2,864 & 3,257 & 2,847 &  10,910 \\
         Nb segments & 48,258 & 3,632 & 2,931 &  10,910 \\
         Nb words & 13.3M & 2.0M & 2.7M & 5.9M \\
         Nb tokens & 32.4M & 9.4M & 6.6M & 11.5M \\
         \bottomrule
    \end{tabular}
\vspace{-2mm}
    \caption{Preprocessed raw data by source type}
    \label{tab:text-stats}
\end{table}

\subsection{Domain-Specific Instructions}
\label{sec:instruct}

Several datasets of domain-specific instructions were generated, for various tasks, with different techniques (using LLMs or expertise), whereas another dataset of general instruction has also been crafted, derived from the literature. In the remainder, instructions are defined as triplets (system prompt, user request, assistant response).

\subsubsection{LLM-Based Generation}
\label{sec:instructgpt}

Instructions have been generated with \texttt{GPT-4.1-mini}\footnote{Version used: \texttt{gpt-4.1-mini-2025-04-14}} for five target tasks: text summarization, titling, multiple-choice question-answering (MCQA), factual QA, and factual summarization. As our objective was to increase the knowledge of the domain, we put a particular effort on factuality. Factual QA is an open QA task on factual information (as opposed to explanations for instance). Factual summarization is specific to News. The objective is to restrict an article to its facts (dates, places, names, etc.).

The prompt used for instruction generation is given in the following frame. The \texttt{\textbf{additional\_information}} field is specific to each task and was conceived in order to favor the diversity of generated instructions.

\begin{promptbox}[colback=white]{System prompt for instruction generation}
You are \textbf{\{persona\}}, with an exhaustive knowledge of LLM instructions generation, your role is to create a set of high-quality \textbf{\{instruction type\}} instructions on the text input provided by the user. All your outputs should be written in french. \textbf{\{additional information\}}

\textbf{Persona} : a senior expert specializing in the defense industry and military affairs. Your expertise covers weapon systems (land, naval, air), emerging technologies (AI, robotics, cyber, space), industrial processes, military R\&D, operational doctrines and strategies, intelligence, as well as the economic aspects of the sector (markets, actors, regulations). You have a thorough understanding of geopolitical issues, international relations, and defense policies
\end{promptbox}

For each task, both a textual and formal formulation of the expected instruction are designed.
Prompts used for instruction generation were designed to encourage diversity in the instructions generated. It contains specific guidelines on how to formulate questions and answers according to the task type. For this, we defined grammars to produce this part of the system prompt.
The following grammar reflects the specific guidelines for the MCQA task and is included in the system prompt in place the \texttt{additional\_information} field.\footnote{Additional generation grammars and Pydantic schemas are provided in Appendix~\ref{annex:instruct}.\label{ftappendix}}

\begin{promptwheelbox}[colback=white]{Generation guidelines: MCQA}
\texttt{\textbf{Prompt}} -> \texttt{\textbf{InitialInstruction}} "Important instruction to follow: You will generate " \texttt{\textbf{NumberOfChoices}}\newline

\texttt{\textbf{InitialInstruction}} -> "Your question must be context-free: this means it should be answerable even without seeing the input text. Your question should concern an atomic fact and the answers should be short \& easily verifiable. The different options provided to the user must all be sensible (but all but one should be actually true). In your justification, you will not refer to the original text."\newline
\texttt{\textbf{NumberOfChoices}} -> "4 different choices: a, b, c, d." | "5 different choices: a, b, c, d, e."
\end{promptwheelbox}

The formal counter-part of the prompt is a set of expected fields in the generated instructions through Pydantic classes. Along with the prompt, this class is used with structured decoding\footnote{\url{https://platform.openai.com/docs/guides/structured-outputs}} to constrain the model to follow this structure.
An example of such classes is given in the following frames for the MCQA task.\footref{ftappendix}
\begin{pydanticbox}[colback=white]{Pydantic: Choice}
\textbf{letter} (Literal["a", "b", "c", "d", "e"]): The letter of the choice\newline
\textbf{answer\_content} (str): A possible answer for the MCQA\newline
\textbf{is\_true} (bool): If answer is true or not.
\end{pydanticbox}

\begin{pydanticbox}[colback=white]{Pydantic: MCQAInstruction}
\textbf{question} (str): The question to ask in the MCQA test\newline
\textbf{choices} (list[Choice]): The possible choices. All must be false except one that is true.\newline
\textbf{justification} (str): The justification behind the correct answer
\end{pydanticbox}

Further curation consisted in removing instructions with explicit references to the support document for the MCQA and factual QA tasks. These (French) terms are "\textit{mentionne}"; "\textit{selon le}"; "\textit{d'après le}"; "\textit{ce document}"; or "\textit{ce texte}".

The task distribution of LLM-generated instructions is provided in Table~\ref{tab:instruct-tasks}, with 90,593 from controlled sources and 37,429 from the additional ones. Controlled instructions were generated from data provided by the EvalLLM2025 organizers, whereas additional instructions were generated from the Ouest-France journalistic corpus.

\begin{table}[t!]
    \scriptsize
    \centering
    \begin{tabular}{@{}lrr@{}}
         \toprule
         \textbf{Instruction type} & \textbf{Controlled sources} & \textbf{Additional (News)}  \\
         \midrule
         Factual QA & 23,767 &  7,447\\
         MCQA & 23,991 &  7,416\\
         Titling & 24,900 & 7,806 \\
         Summarization & 17,935 & 6,024 \\
         Factual summary & -- & 8,736 \\ 
         \midrule
         Total & 90,593 &  37,429 \\
         \bottomrule
    \end{tabular}
    \caption{Task distribution of generated instructions}
    \label{tab:instruct-tasks}
\end{table}

\subsubsection{Expert Instructions}
\label{sec:instructpatrons}

Other tasks were derived using expertise on the data when field with clear inter-relationships were known. First, a task where the model must define one or several acronyms is built from acronym tables parsed in the textual documents. A translation task on technical terms is also built from the original data. Finally, an article generation task (referred to as Long instructions) is built by reversing the summarization task generated with an LLM. To reduce our carbon footprint, user response prompts were built using templates. Examples are reported in Appendix~\ref{annex:instruct}.
This  instruction generation strategy was only applied on controlled sources, leading to 10,572 instructions.

\subsubsection{System Prompts}
\label{sec:amorces_systemes}
The system prompt conditions the assistant in its responses and allows finer control of the model's behavior.
Hence, to finalize our instruction datasets, systems prompts were prefixed to all the generated pairs (user request, assistant response).
To avoid our adapted models being too conditioned by repetitive system prompts and to ensure they maintain the same level of performance on the specific domain regardless of the prompt used by the user, we dynamically built several system prompts  using a grammar, including more or less details on the behavior to adopt in response to the question. The descriptions used in this grammar were first written by hand, then rewritten and enriched using \texttt{Claude-3.7-Sonnet}. In total, this grammar allows for 45 variations of system prompts, which are then randomly associated with the previously generated instructions. The grammar is summarized in Appendix~\ref{annex:instruct}.

\subsection{General Instructions}
\label{sec:instructtulu}
To prevent the adapted model from losing some prior skills, such as general knowledge or the ability to follow instruction formats, we also considered including out-of-domain data. For this, we relied on the \texttt{Tulu 3 SFT mixture}\footnote{\url{https://huggingface.co/datasets/allenai/tulu-3-sft-mixture}} corpus recently proposed for the training of Tülu~3~\cite{lambert2025tulu} models. This dataset is multi-task, multilingual, and very large (about 1 million instructions). Some instructions are also multi-turn, which should help the model keep its conversational capability.
To avoid unbalancing our training data with too many generalist instructions and with the aim of producing a model mainly for French, we produced a filtered version of the \texttt{Tulu 3 SFT mixture} corpus, including only instructions whose main language is French.
The filtering was performed using the LangDetect tool\footnote{\url{https://pypi.org/project/langdetect}}. The filtered version thus obtained contains $5,891$ instructions (hereafter referred to as \textbf{Tulü 3 Fr}).

\paragraph{Instruction statistics.}
Table~\ref{tab:stats_instructions} details the composition of our instruction-tuning datasets. Instructions generated from the adaptation corpus follow the same training, validation and test split as their source segments. The expert-generated long instructions are significantly longer, as they were designed for article-writing tasks.

\begin{table}[t!]
    \centering
    \scriptsize
    \begin{tabular}{@{}lrrcrr@{}}
        \toprule
        \textbf{Instruction set} & \multicolumn{2}{c}{\textbf{\# instructions}} & \textbf{\# tokens} & \multicolumn{2}{c}{\textbf{Avg. length}} \\
        \cmidrule(lr){2-3} \cmidrule(lr){5-6}
         & Total & Train & & User & Assistant \\
        \midrule
        Controlled LLM & 90.6K & 80.0K & 60.9M  & 577  & 93 \\
        Controlled templates & 2.8K & 2.2K & 138K & 39 & 11 \\
        Controlled long & 7.8K & 6.1K & 16.8M & 272 & 2,008 \\
        Additional LLM & 37.4K & 32.9K & 28.0M & 648 & 102 \\
        Tülu 3 Fr & 5.9K & 5.9K & 10.0M & 744 & 946 \\
        \bottomrule
    \end{tabular}
    \caption{Instruction set statistics. Token counts are computed with the Mistral tokenizer. Controlled instructions are derived from data provided by the EvalLLM2025 organizers; additional instructions are derived from the Ouest-France corpus.}
    \label{tab:stats_instructions}
\end{table}

\section{Evaluation Tasks}
\label{sec:evaluation}

To assess the quality of the different trained models, we rely on several complementary and diverse datasets. 
In the following section, we describe the test datasets used for evaluation, as well as the metrics used. When tasks are evaluated by an \textit{accuracy} metric, we describe the details of the answer accuracy evaluation. For generative tasks, several metrics were considered, but we chose to report a MOS-type metric. An average opinion score is estimated over all samples, with a score from 0 to 5 assigned to each sample by the \texttt{GPT-4o-mini} model according to the \textit{LLM As a Judge} principle, indicating the relevance of the generated summary compared to the reference. This pragmatic evaluation protocol was used to guide model development under the time constraints of the challenge.

\subsection{Evaluation Axes}

Three groups of test sets are used for evaluation: the first is derived from synthetic instructions generated from documents (Section~\ref{eval:synt}), the second was provided by \AMIAD and annotated from documents of the French Ministry of the Armed Forces (Section~\ref{eval:amiad}), and the last contains several generic datasets (Section~\ref{eval:gene}). This design reflects the three objectives of the challenge and of our analysis: improving domain behavior, monitoring regressions on general capabilities, and interpreting these gains with respect to the cost of the adaptation pipeline.

\subsubsection{Synthetic Benchmarks} 
\label{eval:synt}
For evaluation, we selected a portion of the instructions described in Section \ref{sec:instruct} from the test partition. To avoid overloading our test sets, we performed random sampling in each instruction set to create a test base from the different data sources. Only instructions derived from controlled sources were retained; instructions generated from the journalistic corpus were not used in these synthetic evaluation sets. Since these tasks share the same generation protocol as part of the training data, they should be interpreted as measuring adaptation to the target task formats and domain content rather than as fully independent benchmarks.
For \textbf{MCQA}, accuracy is computed by extracting the predicted letter using GPT-4o-mini and comparing it to the reference. For \textbf{Factual QA}, a prediction is considered as correct if it contains the reference fact, accepting variations in format (e.g., dates, numbers, punctuation). The text is also normalized to properly handle punctuation and control characters.
For \textbf{Acronyms}, a response is correct if it contains the reference meaning of the acronym. Both the response and the reference are normalized beforehand. If an acronym has multiple meanings, the answer is correct if it includes at least one of them. \textbf{Summary} and \textbf{Titling} are evaluated thanks to the MOS metric described above.

\subsubsection{Benchmarks Provided by \AMIAD}
\label{eval:amiad}
A few test samples provided by \AMIAD were included in our local evaluation protocol. These datasets were annotated from documents of the French Ministry of the Armed Forces. Results should be interpreted with caution due to their small size, and the underlying items are not reproduced in this paper. \textbf{Defense MCQA} is an MCQ-type dataset evaluated using an \textit{accuracy} metric with the same protocol as in the previous section. \textbf{Gold} contains examples of factual questions, with reference answers given as regular expressions, evaluated by accuracy of matching answers.
\textbf{Short summary} contains examples of document summaries restricted to two sentences as output. They are evaluated using the MOS metric described previously. The hallucination-oriented dataset provided in the challenge context was not included in our local evaluation because its automatic validation relied on regular-expression patterns that could reject correct answers.

\subsubsection{Generalist Datasets}
\label{eval:gene}
To evaluate the general model capabilities, and check for performance regression after fine-tuning, we included generalist test datasets.

\textbf{MMLU} corresponds to 570 multiple-choice questions sampled per language from the MMLU corpus~\cite{hendrycks2021measuring} in its English version (/cais/mmlu\footnote{\url{https://huggingface.co/datasets/cais/mmlu}}) and French version (/openai/MMMLU\footnote{\url{https://huggingface.co/datasets/openai/MMMLU}}).
\textbf{IFEval} is extracted from the M-IFEval instruction following corpus~\cite{dussolle-etal-2025-ifeval}, used to evaluate the models' ability to follow formatting constraints. The English version contains 541 samples, while the French version contains 235. The metric reported in our tables reflects the models' ability to satisfy all constraints given for a prompt, with no tolerance~\cite{dussolle-etal-2025-ifeval}.


\section{Model Adaptation}
\label{sec:adapt}
LLMs can be adapted and refined for specific tasks and domains through two primary techniques: \textit{continued pre-training} (\cpt) and \textit{instruction fine-tuning} (\ift). 
\cpt~extends a model's training on new datasets, allowing it to assimilate domain-specific vocabulary and knowledge. \ift, on the other hand, teaches the model new tasks or refines its understanding of existing tasks within a given domain by exposing it to instruction-formatted data. During the adaptation process, two main techniques can be adopted : \textit{full fine-tuning} (FFT), impacting deeply the model by updating all parameters, and \textit{low-rank adaptation} (LoRA), creating low-dimensional matrices to adjust a tiny fraction of trainable parameters while keeping the original weights untouched. For this research, both \cpt~and \ift~methods were sequentially implemented and combined on \doc{Mistral-7B-Instruct-v0.3} and \doc{Qwen2.5-7B-Instruct} models.

\subsection{Parameters Tuning}

The convergence of \cpt~and \ift~methods is crucial to achieve an effective adaptation. For each method, we evaluated multiple hyperparameter configurations and selected the best one based on validation loss during training. \cpt~was run for 3 epochs with a learning rate of $2.0e-05$ and a batch size of 2, while full fine-tuning \ift~used 2 epochs, a learning rate of $2.0e-06$, and a batch size of 16. Key hyper-parameters are listed in Appendix~\ref{annex:hyperparams}. For \ift, unreported experiments showed that an inappropriate \textit{learning rate} can lead to unstable validation loss, as illustrated in Figure~\ref{fig:appendix_lr_comparison_it}.%

LoRA hyper-parameters are very sensitive and depend on the complexity of the adapted domain. We used recommendations from  \citet{lorawithoutregret} to initialize the searching space. Hence, targeting a rank of 16, the scaling factor was fixed to $\alpha = 2* \texttt{lora\_rank}$, the learning rate was set to $2.0e-05$ which corresponds to 10 times the value use for FFT, and we applied LoRA on all layers.

\subsection{Adaptation Configurations}
Six distinct model configurations are compared across two conditions: "\closed" stands for the configurations where only the controlled data sources provided by the EvalLLM2025 organizers are used while "\open" stands for the extended configurations where the additional journalistic data are used for \cpt~ and where several configurations are explored for \ift. These configurations, detailed in Table~\ref{tab:runs}, were designed as targeted comparisons rather than as an exhaustive hyperparameter search: \closedruna~tests a compact \ift-only setting, \closedrunb~adds expertise-based and long instructions, \closedrunc~isolates the effect of \cpt{} on controlled sources, \openruna{} and \openrunb{} test the contribution of journalistic data, and \openrunc{} evaluates whether general French instructions can help preserve broader instruction-following abilities after domain adaptation.

In the \closed~ condition, we first evaluated models adapted solely through \ift. \closedruna~ was fine-tuned on a set of instruction types (\texttt{Summary}, \texttt{Titling}, \texttt{Factual QA}, and \texttt{MCQA}) generated from controlled sources, as described in Section~\ref{sec:instructgpt}. Then, \closedrunb~ expanded upon \closedruna~ by including instructions generated from templates on specific documents and long instructions (Section \ref{sec:instructpatrons}). Finally, \closedrunc~ uses the same \ift{} data as \closedrunb, but adds a preliminary \cpt{} step on the controlled sources.

For the models in the \open~ condition, we systematically applied the \cpt~ step on all controlled sources and News. \openruna~ has exploited instructions produced only from the controlled sources, while for \openrunb~ we also used instructions produced from News data. Finally, for \openrunc, a set of generalist instructions in French (see Section \ref{sec:instructtulu}) was used as a complementary set of instructions.

\begin{table}[t!]
    \centering
    \scriptsize
    \setlength{\tabcolsep}{4pt}
    \begin{tabular}{@{}l@{}c@{~~}c c@{~~}c@{~~}c@{}}
        \toprule
        & \multicolumn{2}{c}{\textbf{CPT Data}} & \multicolumn{3}{c}{\textbf{IFT Data}} \\
        \cmidrule(lr){2-3} \cmidrule(lr){4-6}
        \textbf{Model} & Controlled & Additional & Controlled & Additional & Tülu 3 Fr \\
        \midrule
        \closedruna & & & LLM & & \\
        \closedrunb & & & LLM, Expertise & & \\
        \closedrunc & \checkmark & & LLM, Expertise & & \\
        \openruna & \checkmark & \checkmark & LLM, Expertise & & \\
        \openrunb & \checkmark & \checkmark & LLM, Expertise & LLM & \\
        \openrunc & \checkmark & \checkmark & LLM, Expertise & LLM & \checkmark \\
        \midrule
        \textbf{\# Instr.} & --- & --- & 88.3k & 32.9k & 5.9k \\
        \textbf{\# Tokens} & 48.6M & 11.5M & 67.2M & 24.3M & 10.0M \\
        \bottomrule
    \end{tabular}
\vspace{-2mm}
    \caption{Configuration of evaluated models. For \cpt{}, controlled data correspond to the documents provided by the EvalLLM2025 organizers, while additional data correspond to the Ouest-France journalistic corpus. LLM and Expertise are for LLM-generated and expertise-based instructions. Bottom row shows the total number of tokens w.r.t. Mistral tokenizer.}
    \label{tab:runs}
\end{table}

\section{Experimental Results}
\label{sec:experimental_results}

\subsection{Evaluation of the Various Configurations}
\label{sec:results}
The results obtained on the evaluation datasets described in section \ref{sec:evaluation} are provided in Table \ref{tab:merged_results}. For this first series of experiments, all adapted models are built upon the same Mistral-7B starting point. Baselines are provided with three general models\footnote{Versions: \texttt{Mistral-7B-Instruct-v0.3}, \texttt{Mistral\-Small-24B-Instruct-2501}, \texttt{gpt-4o-mini-2024-07-18}.}: the Mistral-7B starting point of our experiments, a Mistral-24B-Instruct model and GPT-4o-mini. Ranks are provided for each task along with an average rank for each group of tasks. This allows us to aggregate in a single value groups of tasks that do not share the same evaluation metrics. We also computed the percentage of improvement of each adapted model with respect to the corresponding unadapted Mistral-7B model, and we provide the average improvement for each group of tasks, which can be negative if adaptation has a negative impact on performances. These relative improvements can be very high as an \textit{artefact} of the very low baseline performances, but they are a useful objective indicator of the models behavior. Finally, in order to have a single value for comparison, we also provide the global average rank for each model which is an average of the group average ranks weighted by the amount of sample of each group.
\input{results_mistral}

\paragraph{Domain-specific synthetic tasks}

Our evaluation reveals distinct performance patterns across adaptation strategies. A first observation is that \ift{} alone is a strong and stable baseline for generative domain tasks. The \closedruna~and \closedrunb~models, which rely on \ift~only, perform well on Summarization and Titling tasks, surpassing the baseline performances. This result should be put into perspective by the fact that the test instructions were generated using protocols identical to those of the training instructions. In this context, the \ift~phase is similar to task-specific fine-tuning.

A second observation is that \cpt{} has an ambivalent effect. Several models subjected to \cpt~show diminished performance on generative tasks like summarization and titling, as measured by our \textit{LLM-as-a-judge} MOS metric. Indeed, in some cases, models with \cpt~tend to produce longer outputs or loop in their responses. The \openrunc~version in the open condition achieves more acceptable performances, likely thanks to the contribution of generalist instructions from the Tülu corpus. This suggests that \cpt{} can be useful for domain knowledge acquisition, but that a sufficiently diverse \ift{} phase is required to recover robust instruction-following behavior.

For the MCQA task, even the best-performing baseline models struggled, achieving less than 70\% accuracy, highlighting a clear knowledge specificity challenge. The reference model performed even worse, at 57.5\% accuracy. Our adapted 7B models improved upon this, reaching around 65\% accuracy. 
The \closedrunc~run with \cpt~ shows lower performance which can be explained by formatting issues, with overly long and looping responses hindering result usability.

Finally, the factual question and acronym tasks generally show very low performance, although adaptation produces a notable improvement. The extended configurations suggest that journalistic data can contribute useful factual knowledge even on tasks that are not drawn from the journalistic context, but this effect is entangled with the amount and diversity of \ift{} data. Despite this, there is still room for improvement for the injection of factual knowledge.

\paragraph{Domain-specific real tasks}

Even though these results should be interpreted with caution due to the small number of samples, they reveal a trend that confirms previous observations on the synthetic evaluation sets. Models that include \cpt{} tend to better capture domain knowledge, while adding generalist instructions in the \ift~step appears useful for preserving performance on generative tasks.

\paragraph{General tasks}
Performance on the MMLU benchmark tends to decrease in several configurations involving \cpt, especially when the subsequent \ift{} data is less diverse. In contrast, \ift~alone in \closedruna~and \closedrunb~does not yield any degradation on this task, and even slightly improves on the French sample compared to the 7B base model. This confirms that the main practical issue is not only to inject domain knowledge, but to do so without erasing useful general-purpose behaviors.

Regarding the instruction following IFEval test set, \closedruna~brings a gain compared to the initial 7B instruct model. The \cpt~step leads to a degradation in performance except for the \openrunc, where Tülu 3 Fr instructions were used, reintroducing diversity (including code instructions). This confirms several previous analyses, according to which \cpt~ on an instruct model can be beneficial for domain adaptation, provided that a subsequent fine-tuning phase on sufficiently rich instructions is performed to compensate for the loss of the model's instruction-following abilities.
\subsection{Contrastive Experiments}
\label{sec:contrastive_expe}
Table~\ref{tab:contrastive_results} presents a series of contrastive experiments with the same conventions and metrics as Table~\ref{tab:merged_results}. 

\input{results_qwen}
First, we wanted to compare FFT with low rank adaptation for \ift. Secondly, we wanted to evaluate the impact of the original model by starting from another type of base model, namely \qwensept. To this end we have selected two adaptation configurations, namely \closedruna~and \openrunc. They correspond to the two best configurations in the previous setting and to the extreme cases of respectively only \ift~ with a limited amount of generated instructions and a combination of \cpt~and \ift~ with the maximum amount of data available.

First, the results show that the Qwen-7B (Qwen2.5-7B) baseline is superior to the Mistral-7B baseline, especially for the generic benchmarks, but this can be explained by many factors, including the recency of the model and the amount of data used for training. However, both models struggle on factual domain-specific tasks. Interestingly, despite the advantage of the baseline model, the adapted Mistral-7B models outperform the adapted Qwen2.5-7B ones, especially in Full Fine Tuning configurations. This suggests that a stronger general-purpose starting point is not necessarily the easiest model to adapt in a narrow domain setting.
The \closedruna~and \openrunc~configurations with FFT yield a smaller relative improvement on domain-specific tasks when adaptation is achieved from Qwen2.5-7B, and more spectacular is the performance drop on generic tasks. This result could be in line with recent observations from \citep{springer2025overtrained} where the authors highlighted that overtrained LLMs are harder to finetune. Interestingly again, this can be corroborated by the results obtained with LoRA on our \closedruna~configuration. Here, the results show that LoRA adaptation has a limited impact (and even negative impact for Mistral-7B) on domain-specific tasks and yields a small degradation (around -2.5\%) on generic tasks. The difference is particularly important for generic tasks on models adapted from Qwen2.5-7B suggesting that LoRA has less impact than FFT for overtrained models.
Overall, the conclusion of these contrastive experiments is that the \closedruna~and \openrunc~configurations with FFT from Mistral-7B remain the most performing configurations on domain-specific tasks, with the models ranking the first two places for the set of models compared in Table~\ref{tab:merged_results}. We can also observe a language-specific phenomenon as the drop in performance is higher for generic tasks in French, especially for IFEval-Fr, while both generic tasks in French are improved by our adaptation on domain-specific data for Mistral-7B.

\subsection{Carbon Cost Evaluation}
\label{annex:carbon}
Table \ref{tab:stats_carbon_consumption} provides the evaluation of the carbon cost of the different adaptation steps for the models adapted from \mistralsept. We detail the cost related to the training steps (\ift~with full fine-tuning and \cpt~where applicable), as well as the cost related to instruction generation for the \ift~step. Figure~\ref{fig:carbon_performance} relates this total adaptation cost to the average performance improvement from Tables~\ref{tab:merged_results} and~\ref{tab:contrastive_results}. Detailed costs, including LoRA and Qwen configurations, are provided in Appendix~\ref{annex:carbon_details}.
Instruction generation was performed using \texttt{GPT-4.1-mini} on a server located in Norway. As no details on the model architecture were shared by OpenAI, we use the \href{https://ecologits.ai/latest/}{EcoLogits} calculator to obtain an estimate based on the number of tokens generated for the creation of the instruction set. In total, 16,901,684 \texttt{GPT-4.1-mini} tokens were generated (including the generation of all fields of the structured output), for all partitions.

Adaptation was carried out on a cluster of 8 H200 GPUs located in France, each with 141 GB of GPU memory.
The carbon equivalent values consumed by our models were estimated using the \textit{Green Algorithms calculator}\footnote{\href{https://calculator.green-algorithms.org/}{https://calculator.green-algorithms.org/}}.

\begin{table}[t!]
    \centering
    \scriptsize
    \begin{tabular}{@{}lccc@{}}
         \toprule
         \textbf{Model} & \textbf{\cpt} & \textbf{\ift} & \textbf{Instruction generation} \\
         \midrule
         \closedruna & 0 & 385 (7.5) & 1,420 (45.9) \\
         \closedrunb & 0 & 387 (7.5) & 1,420 (45.9) \\
         \closedrunc & 724 (14.1) & 388 (7.6) & 1,420 (45.9) \\
         \midrule
         \openruna & 930 (18.1) & 386 (7.5) & 1,420 (45.9) \\
         \openrunb & 930 (18.1) & 560 (10.9) & 1,730 (58.9) \\
         \openrunc & 930 (18.1) & 623 (12.2) & 1,730 (58.9) \\
         \bottomrule
    \end{tabular}
     \caption{Carbon cost in gCO2e (and in kWh). \cpt~in \texttt{Ext} mode was performed only once.}
    \label{tab:stats_carbon_consumption}
\end{table}

\begin{figure}[t!]
    \centering
    \includegraphics[width=\linewidth]{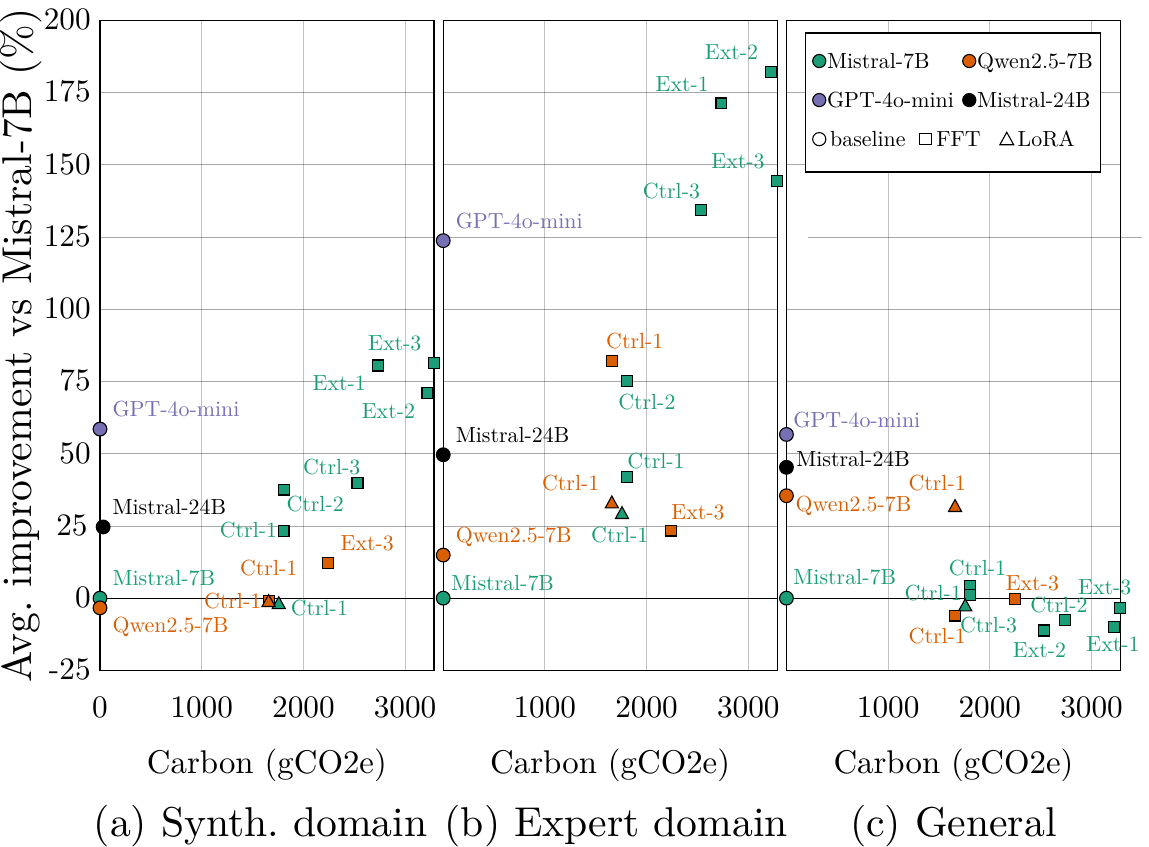}
    \caption{Performance as a function of carbon cost (instruction generation + adaptation). Performance is given as the average relative improvement with respect to the Mistral-7B baseline, computed separately for each evaluation group: synthetic domain tasks (a), expert domain tasks (b), and general tasks (c).}
    \label{fig:carbon_performance}
\end{figure}

The carbon equivalent is an interesting measure to observe; however, it depends heavily on the location of the compute cluster. For example, according to this calculator, for the same energy consumption, the CO2 equivalent of training in Germany is 6.5 times higher than in France. This is why we also indicate the equivalent in kWh.

Interestingly, this evaluation reveals that the most consuming step is actually the distillation process with instruction generation. This observation broadens the notion of efficient adaptation: reducing the cost of fine-tuning is important, but controlling the volume and production process of synthetic instructions can be just as decisive. Still, overall, it appears that the best results are obtained with the most consuming setups.

\section{Conclusion}
We have detailed our approach to adapt \mistralsept~ and the \qwensept~ models for the French Defense sector, in the context of the EvalLLM2025 challenge organized by \AMIAD. We have focused on two key areas: creating a diverse set of training instructions and establishing a multi-faceted evaluation protocol across multiple tasks and skills. This allowed us to evaluate our models in several configurations depending on the selection of data sources and the adaptation strategies. The controlled \cpt{} and \ift{} datasets and the adapted models that can be publicly released are distributed through the Orange Hugging Face collection.
Our experiments show that adapted models from a Mistral-7B starting point exhibit superior domain-specific knowledge and task processing abilities within the target domain. They also show that this improvement must be interpreted as a trade-off: \ift{} alone provides a strong adaptation baseline, \cpt{} can improve factual domain knowledge but may degrade generation quality and instruction following, and diverse follow-up instruction tuning is important to recover general capabilities.
Finally, we provide results showing that the best baseline is not necessarily the best choice for domain adaptation, which should be explored more deeply in future works to better understand this phenomenon and provide generalizable insights for other applicative domains. The carbon evaluation further suggests that efficient adaptation should consider not only training cost, but also the cost of producing synthetic instruction data.

\section{Limitations}
Several points in the complete process can still be improved. For example, the cleaning and filtering of documents upstream is improvable (we could have concatenated short segments rather than filtering them). It would also be interesting to better exploit images and tables.
As presented in the preprocessing section, the text of PDF files is extracted directly or using OCR. However, we did not perform additional processing to properly handle tables. Similarly, we did not exploit images at all. It would also be possible to generate textual descriptions of images to enrich our dataset with additional information.
Regarding the amount of instructions generated, we currently generate only one instruction per segment. However, the segments mostly contain enough content to generate several instructions on different knowledge points.
As for the adaptation itself, we focused on knowledge and instruction compliance, but it would also be interesting to work on the style of the answers provided by the adapted models (notably with reinforcement approaches). Currently, our adapted models produce rather brief answers compared to the original \mistralsept~model. During a human evaluation of the models of the Arena type (not included in this paper), this was a recurring comment penalizing the produced models. In addition, the Markdown formatting of answers by some models such as \texttt{GPT-4.1-mini} was appreciated and could tip user preference for this model when both answers were factually correct.
We also acknowledge that the evaluation approach based on \textit{LLM as a judge} is debatable, but in the context of this study, we had to opt for a pragmatic evaluation approach to guide developments and be able to obtain a large range of evaluation results. We also acknowledge that the results should be confirmed with more foundation models.

\section{Ethics statement}
This work is not restricted to the Defense domain and French language and can be transposed for many different contexts where sovereignty and sustainability are at stakes with "small" LLMs that combine precise domain knowledge and generic linguistic and task related skills. The intended use cases considered in this paper are administrative and documentary; the models are not designed or evaluated for operational military decision support.
We are aware that exploiting ministerial documents or journalistic material must be compliant with access rules, security constraints and copyrights. This is why we distinguished between different data sources in order to assess their relative impact in the whole pipeline, and why non-public documents and evaluation items are not reproduced in the paper.
Furthermore, we evaluated the energy consumption of our approach and advocate for this good practice. 
\section*{Acknowledgments}
This work was initiated in the context of the EvalLLM2025 challenge organized by \AMIAD, within the French Ministry of the Armed Forces. We thank \AMIAD{} for providing the challenge data and annotated evaluation sets. The work was conducted as part of a collaboration between Orange Research and Ouest-France: Ouest-France provided access to selected journalistic archives and contributed to data and instruction preparation, while Orange Research conducted the preparation of the \AMIAD{} data, instruction generation, model training and evaluation.
\bibliography{references}

\appendix

\section{Instruction Generation Details}
\label{annex:instruct}

The instruction-generation prompt combines a task-independent persona with task-specific constraints. For MCQA, the additional information is generated by the grammar shown in Section~\ref{sec:instructgpt}. For the other LLM-generated tasks, the generation constraints are lighter: summarization prompts either contain no additional constraint or explicitly ask for a generic summarization request, titling prompts vary the expected style and document type, and factual QA relies on the shared persona without extra constraints.

\subsection{Pydantic Schemas}

Structured outputs were enforced with Pydantic schemas. The MCQA schema is illustrated in Section~\ref{sec:instructgpt}; the other schemas used for LLM-based instruction generation are listed below.

\begin{pydanticbox}[colback=white]{SummarizationInstruction}
\textbf{summarization\_question} (str): short user request asking for a summary, e.g. "Resumer le texte".\newline
\textbf{summary} (str): non-empty summary of the text provided by the user.
\end{pydanticbox}

\begin{pydanticbox}[colback=white]{TitlingInstruction}
\textbf{titling\_question} (str): user request asking to title a document, with possible stylistic constraints.\newline
\textbf{title} (str): generated title following the conditions expressed in the request.
\end{pydanticbox}

\begin{pydanticbox}[colback=white]{FactualQAInstruction}
\textbf{identified\_fact} (Fact): atomic fact identified in the text, with its value and type.\newline
\textbf{question} (str): user question whose answer should contain the identified fact.\newline
\textbf{answer} (str): natural-language answer containing the identified atomic fact.\newline
\textbf{Fact.fact\_target\_value} (str | int | float): target value, normalized for numbers and dates.\newline
\textbf{Fact.fact\_target\_type} (str): type of fact being evaluated.
\end{pydanticbox}

\begin{pydanticbox}[colback=white]{FactualSummary}
\textbf{summary} (list[Fact]): important facts summarizing the article.\newline
\textbf{Fact.fact} (str): sentence summarizing one important fact from the article.\newline
\textbf{Fact.question} (str): question associated with the extracted fact.
\end{pydanticbox}

Table~\ref{tab:appendix_instruction_examples} gives a compact sample of the instruction formats used to instantiate the schemas, covering factual QA, MCQA, titling and factual summaries.

\begin{table}[t!]
    \centering
    \scriptsize
    \begin{tabular}{p{1.35cm}p{2.55cm}p{2.55cm}}
        \toprule
        \textbf{Type} & \textbf{User request} & \textbf{Assistant response} \\
        \midrule
        Factual QA & What was the launch date of the Klaxoon experiment at the Ministry of the Armed Forces? & The experiment was launched on March 28, 2023. \\
        MCQA & Which island hosts Dzaoudzi airport, used for A400M humanitarian freight arrivals? & The correct answer is Petite-Terre, Mayotte. \\
        Titling & Generate a relevant title for the document above. & Inauguration of Ream Naval Base in Cambodia: a Strategic Issue Between China and the United States. \\
        Factual summary & List the important facts from the following text. & A bullet list of dated facts, named entities and project funding information. \\
        \bottomrule
    \end{tabular}
    \caption{Examples of generated instruction formats.}
    \label{tab:appendix_instruction_examples}
\end{table}

Template-based expert instructions were used for acronym definition, technical-term translation and long article generation. The system-prompt grammar alternates between empty, generalist and defense-specialist prompts, with optional format-following directives. This produced 45 variants that were randomly assigned to instruction instances.

\section{Training Hyperparameters}
\label{annex:hyperparams}

Table~\ref{tab:appendix_hyperparams} summarizes the main optimization settings used for the Mistral adaptation runs; Figure~\ref{fig:appendix_lr_comparison_it} illustrates why the lower \ift{} learning rate was retained.

\begin{table}[t!]
    \centering
    \scriptsize
    \begin{tabular}{p{2.6cm}p{1.8cm}p{1.8cm}}
        \toprule
        \textbf{Parameter} & \textbf{\cpt} & \textbf{\ift{} FFT} \\
        \midrule
        Epochs & 3 & 2 \\
        Learning rate & $2.0e-05$ & $2.0e-06$ \\
        Scheduler & cosine & cosine \\
        Per-device train batch size & 2 & 16 \\
        Gradient accumulation & 64 & 16 \\
        Precision & bf16 & bf16 \\
        Optimizer & paged AdamW 32-bit & paged AdamW 32-bit \\
        Warmup ratio & 0.05 & 0.05 \\
        Weight decay & 0.1 & 0.1 \\
        Gradient checkpointing & yes & yes \\
        \bottomrule
    \end{tabular}
    \caption{Key training hyperparameters used for the main Mistral-7B adaptation experiments.}
    \label{tab:appendix_hyperparams}
\end{table}

LoRA experiments used rank $r=16$, $\alpha=32$, a learning rate of $2.0e-05$, and all linear layers as target modules. For distributed full fine-tuning, experiments used DeepSpeed ZeRO-3 with CPU offloading for optimizer states and parameters.

\begin{figure}[t!]
\centering
\includegraphics[width=\columnwidth]{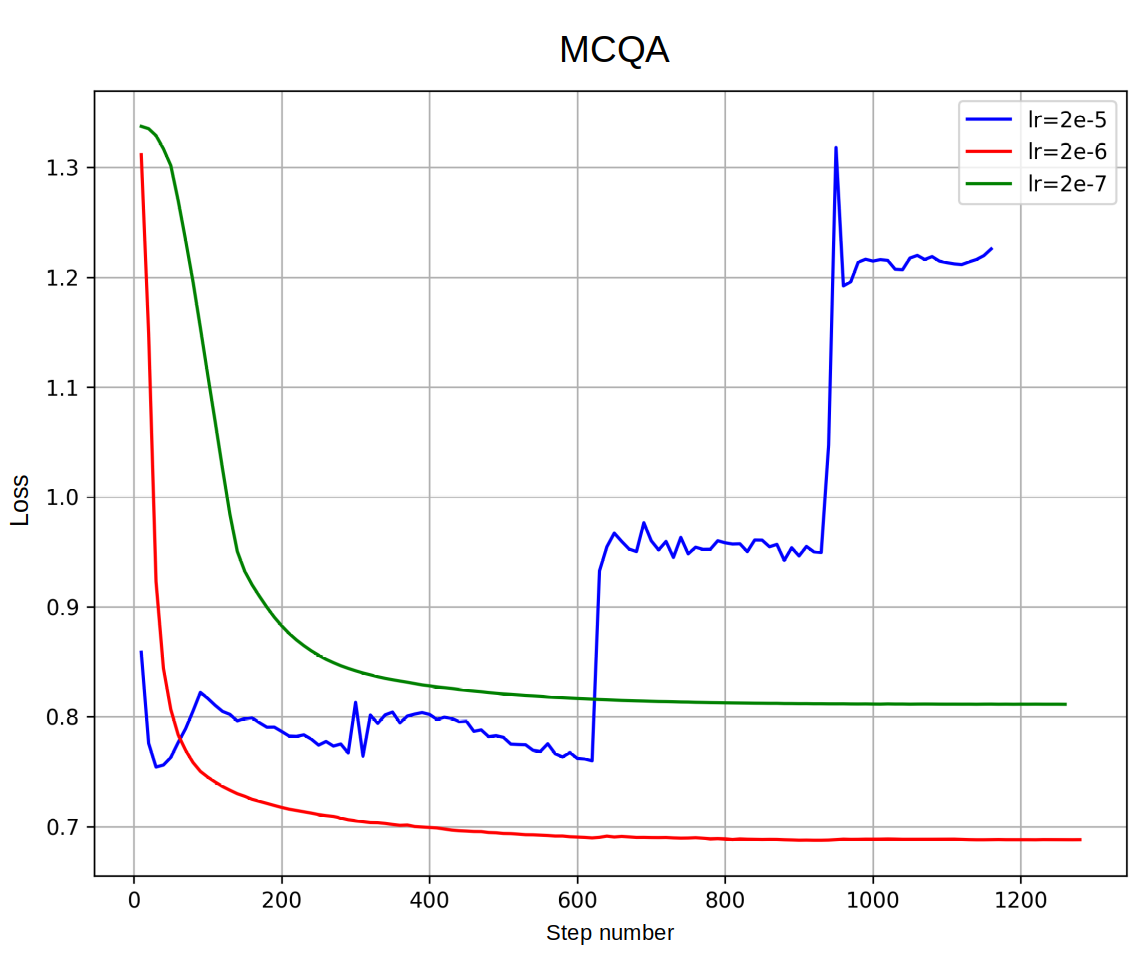}
\caption{Validation loss during full fine-tuning of \mistralsept{} on the MCQA task for different learning rates.}
\label{fig:appendix_lr_comparison_it}
\end{figure}

\section{Carbon Cost Details}
\label{annex:carbon_details}

Tables~\ref{tab:appendix_carbon_models} and~\ref{tab:appendix_carbon_generation} separate the adaptation cost from the instruction-generation cost, making visible the contribution of LoRA, the Qwen runs and the additional-data condition.

\begin{table}[t!]
\centering
\scriptsize
\begin{tabular}{ccccc}
\toprule
\multicolumn{3}{c}{\textbf{Model}} & \textbf{\cpt} & \textbf{\ift} \\
\cmidrule(lr){1-3}
\textbf{Name} & \textbf{Method} & \textbf{Data setup} & & \\
\midrule
Mistral-7B & FFT & \closedruna & 0 & 385 (7.5) \\
Mistral-7B & LoRA & \closedruna & 0 & 338 (6.6) \\
Mistral-7B & FFT & \closedrunb & 0 & 387 (7.5) \\
Mistral-7B & FFT & \closedrunc & 724 (14.1) & 388 (7.6) \\
Mistral-7B & FFT & \openruna & 930 (18.1) & 386 (7.5) \\
Mistral-7B & FFT & \openrunb & 930 (18.1) & 560 (10.9) \\
Mistral-7B & FFT & \openrunc & 930 (18.1) & 623 (12.2) \\
\midrule
Qwen2.5-7B & FFT & \closedruna & 0 & 240 (7.1) \\
Qwen2.5-7B & LoRA & \closedruna & 0 & 238 (4.7) \\
Qwen2.5-7B & FFT & \openrunc & 140 (2.8) & 374 (7.3) \\
\bottomrule
\end{tabular}
\caption{Detailed carbon cost of model adaptation, in gCO2e and kWh in parentheses. \cpt{} was performed only once when shared by several runs.}
\label{tab:appendix_carbon_models}
\end{table}

\begin{table}[t!]
\centering
\scriptsize
\begin{tabular}{lc}
\toprule
\textbf{Data source} & \textbf{Instruction generation} \\
\midrule
\texttt{Controlled} & 1,420 (45.9) \\
\texttt{Controlled + Additional} & 1,730 (58.9) \\
\bottomrule
\end{tabular}
\caption{Carbon cost of instruction generation, in gCO2e and kWh in parentheses.}
\label{tab:appendix_carbon_generation}
\end{table}

\end{document}

%% file: results_mistral.tex
\begin{table*}[ht] 
\centering
\scriptsize
\begin{tabular}{@{}lcc>{\columncolor{gray!15}}ccccccc@{}}
\toprule
\textbf{Task} & \scriptsize{\texttt{GPT-4o-mini}} & \scriptsize{\texttt{Mistral-24B}} & \scriptsize{\texttt{Mistral-7B}} & \scriptsize{\closedruna} & \scriptsize{\closedrunb} & \scriptsize{\closedrunc} & \scriptsize{\openruna} & \scriptsize{\openrunb} & \scriptsize{\openrunc} \\
\midrule
\textbf{\textit{Domain synth.}} & {\scriptsize(\underline{3.2})} & {\scriptsize(5.4)} & {\scriptsize(7.2)} & {\scriptsize(4.2)} & {\scriptsize(4.8)} & {\scriptsize(7.0)} & {\scriptsize(4.0)} & {\scriptsize(5.2)} & {\bf\scriptsize(3.6)} \\
Summary (620) & 3.83\rang{3} & 3.55\rang{5} & 3.24\rang{6} & \textbf{\underline{3.93}}\rang{1} & 3.86\rang{2} & 2.10\rang{9} & 2.66\rang{7} & 2.58\rang{8} & 3.66\rang{4} \\
Titling (542) & 3.38\rang{3} & 3.26\rang{5} & 3.27\rang{4} & \textbf{\underline{3.81}}\rang{1} & 3.76\rang{2} & 2.06\rang{9} & 2.32\rang{7} & 2.22\rang{8} & 3.25\rang{6} \\
MCQA (2,083) & \underline{69.1}\rang{1} & 68.1\rang{2} & 57.5\rang{9} & 65.4\rang{5} & 64.4\rang{7} & 62.2\rang{8} & 65.5\rang{4} & 65.1\rang{6} & \textbf{65.6}\rang{3} \\
Factual QA (2,029) & 9.6\rang{5} & 6.5\rang{8} & 5.6\rang{9} & 9.2\rang{6} & 6.8\rang{7} & 10.3\rang{4} & \textbf{\underline{13.2}}\rang{1} & 12.0\rang{2} & 11.3\rang{3} \\
Acronyms (128) & 10.9\rang{4} & 7.0\rang{7} & 3.9\rang{8} & 3.9\rang{8} & 8.6\rang{6} & 10.9\rang{5} & \textbf{\underline{15.6}}\rang{1} & 14.8\rang{2} & 14.8\rang{2} \\
\midrule
\scriptsize{Average improvement} &  &  & -- & \scriptsize{+23.2\%} & \scriptsize{+37.6\%} & \scriptsize{+39.9\%} & \scriptsize{+80.5\%} & \scriptsize{+70.9\%} & \scriptsize{\underline{\textbf{+81.5\%}}} \\

\midrule
\textbf{\textit{Domain expert}} & {\scriptsize(\underline{2.3})} & {\scriptsize(4.0)} & {\scriptsize(8.0)} & {\scriptsize(5.3)} & {\scriptsize(5.0)} & {\scriptsize(5.3)} & {\scriptsize(4.3)} & {\scriptsize(3.0)} & {\scriptsize(3.7)} \\

Defense MCQA (30) & \underline{66.7}\rang{1} & 60.0\rang{3} & 43.3\rang{9} & 50.0\rang{7} & 50.0\rang{7} & 56.7\rang{4} & 56.7\rang{4} & \textbf{63.3}\rang{2} & 53.3\rang{6} \\
Gold (10) & 40.0\rang{5} & 20.0\rang{7} & 10.0\rang{9} & 20.0\rang{7} & 30.0\rang{6} & 50.0\rang{3} & \textbf{\underline{60.0}}\rang{1} & \textbf{\underline{60.0}}\rang{1} & 50.0\rang{3} \\
Short Summary (10) & \underline{3.40}\rang{1} & 3.20\rang{2} & 2.90\rang{6} & \textbf{3.20}\rang{2} & \textbf{3.20}\rang{2} & 2.10\rang{9} & 2.40\rang{8} & 2.90\rang{6} & \textbf{3.20}\rang{2} \\
\midrule
\scriptsize{Average improvement} &  &  & -- & \scriptsize{+27.3\%} & \scriptsize{+65.1\%} & \scriptsize{+139.9\%} & \scriptsize{+170.4\%} & \scriptsize{\underline{\textbf{+182.4\%}}} & \scriptsize{+141.2\%}  \\

\midrule

\textbf{\textit{General}} & {\scriptsize(\underline{1.0})} & {\scriptsize(2.0)} & {\scriptsize(5.3)} & {\scriptsize(3.8)} & {\scriptsize(4.5)} & {\scriptsize(7.8)} & {\scriptsize(6.8)} & {\scriptsize(7.8)} & {\scriptsize(6.0)} \\
MMLU-En (570) & \underline{79.8}\rang{1} & 72.6\rang{2} & 53.2\rang{4} & 51.2\rang{6} & \textbf{53.3}\rang{3} & 48.1\rang{9} & 51.4\rang{5} & 48.9\rang{7} & 48.4\rang{8} \\
MMLU-Fr (570) & \underline{76.8}\rang{1} & 66.8\rang{2} & 48.6\rang{4} & \textbf{49.5}\rang{3} & 47.5\rang{5} & 43.0\rang{6} & 42.3\rang{8} & 42.3\rang{8} & 42.6\rang{7} \\
IFEval-En (541) & \underline{80.0}\rang{1} & 76.9\rang{2} & 48.4\rang{8} & \textbf{55.5}\rang{3} & 54.5\rang{4} & 44.5\rang{9} & 49.7\rang{6} & 49.0\rang{7} & 50.3\rang{5} \\
IFEval-Fr (235) & \underline{79.6}\rang{1} & 77.0\rang{2} & 51.9\rang{5} & \textbf{54.0}\rang{3} & 48.5\rang{6} & 43.8\rang{7} & 43.4\rang{8} & 41.3\rang{9} & 53.6\rang{4} \\
\midrule
\scriptsize{Average improvement} &  &  & \textbf{--} & \scriptsize{-13.8\%} & \scriptsize{-13.5\%} & \scriptsize{-4.6\%} & \scriptsize{-17.4\%} & \scriptsize{-13.5\%} & \scriptsize{-16.2\%}  \\
\midrule
\textbf{Weighted avg. rank} & \underline{2.6} & 4.5 & 6.7 & \textbf{4.1} & 4.7 & 7.2 & 4.7 & 5.9 & 4.2 \\
\bottomrule
\end{tabular}
\caption{Scores (and ranks) for all tasks. All models adapted from Mistral-7B. Bold: best of 7B models; Underline: best of all; light gray: baseline model. The support number of samples is indicated for each task.}
\label{tab:merged_results}
\end{table*}

%% file: results_qwen.tex
\begin{table*}[t] 
\centering
\scriptsize
\hspace*{-0.5cm}
\begin{tabular}{@{}l>{\columncolor{gray!15}}cccc>{\columncolor{gray!15}}cccc@{}}
\toprule
\textbf{Task} & \textbf{\texttt{Mistral-7B}} & \texttt{\closedruna} & \texttt{\closedruna} & \texttt{\openrunc} & \textbf{\texttt{Qwen2.5-7B}} & \texttt{\closedruna} & \texttt{\closedruna} & \texttt{\openrunc} \\
\textbf{\ift~ Method} &  & \texttt{LoRA} & \texttt{FFT} & \texttt{FFT} &  & \texttt{LoRA} & \texttt{FFT} & \texttt{FFT}  \\

\midrule
\textbf{\textit{Domain synth. tasks}} & {\scriptsize(6.2)} & {\scriptsize(5.4)} & {\scriptsize(\underline{1.8})} & {\scriptsize(2.6)} & {\scriptsize(5.8)} & {\scriptsize(3.8)} & {\scriptsize(4.4)} & {\scriptsize(5.2)} \\
Summary (620 samples) & 3.24\rang{7} & 3.58\rang{4} & \textbf{\underline{3.93}}\rang{1} & 3.66\rang{3} & 3.3\rang{6} & \textbf{3.67}\rang{2} & 3.35\rang{5} & 3.09\rang{8} \\
Titling (542) & 3.27\rang{6} & 3.31\rang{4} & \textbf{\underline{3.81}}\rang{1} & 3.25\rang{7} & 3.02\rang{8} & 3.39\rang{3} & \textbf{3.43}\rang{2} & 3.28\rang{5}  \\
MCQA (2,083) & 57.5\rang{8} & 58.4\rang{7} & 65.4\rang{2} & \textbf{\underline{65.6}}\rang{1} & 64.5\rang{5} & \textbf{65.3}\rang{3} & 64.5\rang{5} & 65.3\rang{3}  \\
Factual QA (2,029) & 5.6\rang{5} & 5.5\rang{6} & 9.2\rang{2} & \textbf{\underline{11.3}}\rang{1} & \textbf{6.6}\rang{3} & 5.9\rang{4} & 4.2\rang{7} & 4.0\rang{8}  \\
Acronyms (128) & 3.9\rang{3} & 3.1\rang{6} & 3.9\rang{3} & \textbf{\underline{14.8}}\rang{1} & 2.3\rang{7} & 2.3\rang{7} & 3.9\rang{3} & \textbf{7.0}\rang{2}  \\
\midrule
\scriptsize{Average improvement} & -- & \scriptsize{-1.8\%} & \scriptsize{+23.2\%}  & \scriptsize{\underline{\textbf{+81.5\% }}} & -- & \scriptsize{+2.8\%} & \scriptsize{+9.7\%}  & \scriptsize{\textbf{+33.7\% }} \\
\midrule
\textbf{\textit{Domain real tasks}} & {\scriptsize(6)} & {\scriptsize(5.3)} & {\scriptsize(3.3)} & {\scriptsize(\underline{2.3})} & {\scriptsize(3.3)} & {\scriptsize(4.7)} & {\scriptsize(3.3)} & {\scriptsize(5)} \\
Defense MCQA (30) & 43.3\rang{6} & 36.7\rang{8} & 50.0\rang{5} & \textbf{53.3}\rang{4} & 56.7\rang{3} & 40.0\rang{7} & 63.3\rang{2} & \textbf{\underline{76.7}}\rang{1} \\
Gold (10) & 10.0\rang{6} & 20.0\rang{3} & 20.0\rang{3} & \textbf{\underline{50.0}}\rang{1} & 10.0\rang{6} & 20.0\rang{3} & \textbf{30.0}\rang{2} & 10.0\rang{6} \\
Short Summary (10) & 2.9\rang{6.0} & 3.0\rang{5} & 3.2\rang{2} & \textbf{3.2}\rang{2} & \textbf{\underline{3.3}}\rang{1} & 3.1\rang{4} & 2.9\rang{6} & 2.7\rang{8} \\
\midrule
\scriptsize{Average improvement} & -- & \scriptsize{+29.4\%} & \scriptsize{+41.9\%} & \scriptsize{\underline{\textbf{+144.5\%}}} & -- & \scriptsize{+21.5\%} & \scriptsize{\textbf{+66.5}\%} & \scriptsize{+5.7\%} \\
\midrule

\textbf{\textit{General tasks}} & {\scriptsize(5.8)} & {\scriptsize(5.8)} & {\scriptsize(4.3)} & {\scriptsize(6)} & {\scriptsize(\underline{1})} & {\scriptsize(1.8)} & {\scriptsize(5.5)} & {\scriptsize(5.5)} \\
MMLU-En (570) & \textbf{53.2}\rang{5} & 45.4\rang{8} & 51.2\rang{6} & 48.4\rang{7} & \textbf{\underline{70}}\rang{1} & 67.9\rang{2} & 62.6\rang{3} & 61.2\rang{4} \\
MMLU-Fr (570) & 48.6\rang{7} & \textbf{49.6}\rang{5} & 49.5\rang{6} & 42.6\rang{8} & \textbf{\underline{62.8}}\rang{1} & 62.8\rang{1} & 56.5\rang{3} & 53.7\rang{4} \\
IFEval-En (541) & 48.4\rang{6} & 50.8\rang{4} & \textbf{55.5}\rang{3} & 50.3\rang{5} & \textbf{\underline{74.1}}\rang{1} & 70.6\rang{2} & 42.9\rang{8} & 46.4\rang{7} \\
IFEval-Fr (235) & 51.9\rang{5} & 50.6\rang{6} & \textbf{54.0}\rang{3} & 53.6\rang{4} & \textbf{\underline{66.4}}\rang{1} & 64.7\rang{2} & 27.7\rang{8} & 40.0\rang{7} \\
\midrule
\scriptsize{Average improvement} & -- & \scriptsize{-2.5\%} & \scriptsize{\underline{\textbf{+4.2\%}}} & \scriptsize{-3.5\%} & -- & \scriptsize{-2.6\%} & \scriptsize{-30.2\%} & \scriptsize{-26.2\%}  \\

\midrule
\textbf{Weighted avg. rank} & 6.1 & 5.5 & \underline{\textbf{2.5}} & 3.5 & 4.5 & \textbf{3.3} & 4.7 & 5.2 \\
\bottomrule
\end{tabular}
\caption{Scores (and ranks) for all tasks. Models on the left are adapted from Mistral-7B and from Qwen-7B on the right. Bold: best of each model; Underline: best of all; light gray: baseline model.}
\label{tab:contrastive_results}
\end{table*}